\documentclass[conference,final]{IEEEtran}

\IEEEoverridecommandlockouts

\usepackage[T1]{fontenc}
\usepackage{cite,graphicx,xcolor,booktabs,tikz}
\usetikzlibrary{arrows.meta,positioning}
\usepackage[hidelinks]{hyperref}
\usepackage{amsmath}

\begin{document}
\title{Towards Continually Adaptable and Physically Grounded Motion Agents for Extended Reality}
\author{\IEEEauthorblockN{Gabriele Bleser-Taetz\IEEEauthorrefmark{1}\IEEEauthorrefmark{2}, Florian Simroth\IEEEauthorrefmark{1}\IEEEauthorrefmark{2}, Janki Dodiya\IEEEauthorrefmark{1}, Armin Grasnick\IEEEauthorrefmark{1}, Bertram Taetz\IEEEauthorrefmark{1}\IEEEauthorrefmark{2}}
\IEEEauthorblockA{\IEEEauthorrefmark{1}IT \& Engineering Department, IU International University of Applied Sciences, Erfurt, Germany}
\IEEEauthorblockA{\IEEEauthorrefmark{2}sci-track GmbH, Mesenich, Germany}}


\maketitle
\IEEEpubid{%
  \parbox[t]{\columnwidth}{%
    \footnotesize
    © 2027 IEEE. Personal use of this material is permitted.
    Permission from IEEE must be obtained for all other uses,
    in any current or future media, including
    reprinting/republishing this material for advertising or
    promotional purposes, creating new collective works,
    for resale or redistribution to servers or lists, or
    reuse of any copyrighted component of this work in
    other works.
  }%
}

\begin{abstract}
Embodied agents in extended reality (XR) should be able to understand and generate movement, respond to complex requests, and acquire new skills from demonstrations. We propose (1) a modular target architecture connecting multimodal capture, an XR application with a reasoning-enabled motion-language AI core, and embodied output, and (2) a demonstration-based personalization workflow for extending the AI core with new motion skills. Building on Motion-Agent, the AI core combines a reasoning model with a motion-language model for motion-to-text and text-to-motion. An initial offline implementation connects kinematic capture and text input to a HumanML3D-pretrained Motion-Agent and a Unity application through the SMPL-X model, supporting general motion classes represented in the training data. Applying the personalization workflow to six recorded Pilates exercises (released as a dataset) exposed a bottleneck before expert training: Motion-Agent's discrete motion representation failed to preserve exercise-specific kinematic details. Exploratory retargeting and physics-based execution tests with recorded demonstrations on a simulated humanoid provide a first step toward physical embodiment, also relevant for humanoid robots. Previous benchmark results support the continual-learning component separately, while end-to-end skill acquisition remains open. These findings motivate investigating continuous motion representations and completing the demonstration-to-deployment learning loop.
\end{abstract}

\section{Introduction}
\IEEEpubidadjcol
Extended reality (XR) – including virtual, augmented, and mixed reality – has become a practical medium for training, simulation, and embodied assistance. The next step towards spatial intelligence in XR is the ability to deploy virtual agents that not only converse, but also move, demonstrate, and interact in a physically plausible way within a 3D environment and with user input~\cite{zeng2025xr}.
As an illustrative example, consider an embodied exercise trainer that observes a user's movement, discusses it, and demonstrates exercise-specific motion through its body. 
Embodiment, plausible behavior and interactive responsiveness are central to effective XR experiences, particularly in training, education, and rehabilitation contexts~\cite{slater_place_2009,yang_embodied_2025}, yet current XR agents are commonly limited in one of the following ways: Traditional scripted animation pipelines rely on manual authoring and rule-based logic. This results in a content creation bottleneck that prevents agents from exhibiting adequate behaviors for complex spatial interactions~\cite{hirzle_when_2023}. Connecting AI capabilities to XR via current 
Large Foundation Models also remains an integration  \IEEEpubidadjcol challenge, since these, while proficient in language, struggle  to meet the spatial intelligence requirements of XR, under compute constraints of standalone or edge-based hardware~\cite{zeng2025xr,tang_llm_2025}. Relating to the previous example of a virtual exercise trainer, a useful agent demonstration must retain the movement details that define an exercise (rather than only recognizable broad movement patterns), and a personalized agent must accommodate new exercises without losing earlier skills.

To address this, we propose a continually extensible AI core intended to acquire new skills from demonstrations while retaining earlier capabilities. The AI core builds on Motion-Agent~\cite{wu_motion-agent_2024}, whose reasoning model processes requests and calls MotionLLM, a small foundation model (SFM), for motion-to-text understanding or text-to-motion generation. 

Our contributions are: (1) a modular target architecture linking multimodal capture, an XR application with the above-described continually extensible AI core, and embodied output; (2) an initial offline integration of the pretrained Motion-Agent in Unity and an attempted personalization with a newly captured, publicly released six-exercise Pilates dataset~\cite{bleser_taetz_2026_25018700}; and (3) first results that expose a motion-representation fidelity limitation, complemented by preliminary virtual humanoid retargeting, policy training and execution observations (as physical grounding). Motion-Agent~\cite{wu_motion-agent_2024} and the expert-learning method~\cite{taetz_towards_2026} are used as published. Unlike XR agents relying on scripted animation~\cite{hirzle_when_2023} or language-only LLM integration~\cite{tang_llm_2025}, we target agents that understand, generate, and demonstrate exercise-specific motion and acquire it from demonstrations. Note, Pilates exercises follow the virtual trainer example and are challenging, since they require coordinated movements of the whole body with defined endpoint trajectories.

\section{Related Work}
\subsection{Multimodal Capture and Motion Representation}
Human motion capture systems range from multi-camera marker-based to monocular markerless~\cite{sun_monocular_2021}, wearable inertial measurement unit (IMU)-based~\cite{xenoma_eskin_meva}, and sparse XR-oriented systems using head-mounted displays (HMDs), controllers, and/or a small number of wearable sensors~\cite{caserman_survey_2020}. Recent physics-based approaches such as QuestSim~\cite{winkler_questsim_2022} and QuestEnvSim~\cite{lee_questenvsim_2023} simulate a full-body avatar, including the unobserved legs, from headset and controller input, as similarly inferred by current HMD products. 
Human motion is commonly represented either as skeletal joint trajectories~\cite{han_space-time_2017} or with parametric body models with a mesh surface, such as SMPL-X~\cite{pavlakos_expressive_2019}, which supports body, hand, and facial articulation across capture and rendering. 
Motion-language datasets with sequence-level and/or temporally localized annotations, such as HumanML3D~\cite{guo_generating_2022}, BABEL~\cite{punnakkal_babel_2021}, and CompMo~\cite{xu_dense_2026}, support motion-language learning. 

\subsection{Motion-Language Agents and Continual Learning}
Motion-language models support both motion-to-text (M2T) understanding and text-to-motion (T2M) generation, using discrete motion tokens or continuous latent representations~\cite{wu_motion-agent_2024,wang_motiongpt-2_2024,zhu_motiongpt3_2025}. Motion-Agent~\cite{wu_motion-agent_2024} couples MotionLLM to a reasoning model, allowing conversational requests to be decomposed into motion-language operations. 
Compact SFMs offer an economical basis for recurring agent functions in XR~\cite{belcak_small_2025} and can be fine-tuned via efficient low rank adaptation (LoRA) through a small set of trainable parameters~\cite{hu_lora_2021}. In~\cite{taetz_towards_2026}, this is used for continual learning of motion-language skills (also called experts), in combination with task-agnostic routing (expert selection) during inference time. 

\subsection{Physical Grounding and Embodied Execution}
\label{sec:physics}
Kinematic animation specifies how a body should move, whereas physical execution must also satisfy dynamics, balance, and contacts. For XR agents that demonstrate floor-based exercises or interact with their surroundings, physics-based execution offers contact-consistent motion (e.g., without foot sliding or ground penetration), the possibility of responding to the environment, and a physical plausibility check of generated motion, which kinematic avatars do not provide by design. The same pipeline is also relevant for physically embodied agents, i.e., humanoid robots, since demonstrated or generated skills could ultimately be executed on physical bodies rather than only on virtual ones. Physics-based humanoid imitation typically has two stages. First, retargeting maps a human motion reference onto the robot's morphology. Optimization-based methods such as General Motion Retargeting (GMR)~\cite{araujo_retargeting_2026} solve per-frame inverse kinematics on matched body keypoints. OmniRetarget~\cite{yang_omniretarget_2025} adds interaction and contact constraints to keep the reference kinematically feasible. 
Second, a tracking policy is trained with reinforcement learning~\cite{schulman_proximal_2017} in GPU-parallel physics simulation~\cite{mittal_orbit_2023}. It reproduces the reference under physical constraints and is commonly validated by transferring it to an independent simulator~\cite{todorov_mujoco_2012} before hardware deployment. 
Specialist tracking policy approaches such as BeyondMimic~\cite{liao_beyondmimic_2025} train one policy per reference motion and can reach high fidelity on demanding sequences. Generalist trackers such as TWIST~\cite{ze_twist_2025} and SONIC~\cite{luo_sonic_2025} 
are trained on large motion corpora, e.g., AMASS~\cite{mahmood_amass_2019}, 
and enable online execution of previously unseen motions. Current generalist trackers mainly target upright behavior; beyond kneeling and crawling, sustained floor-based movements as in the Pilates exercises, remain largely open.
This motivates our preliminary retargeting, policy training and execution tests for an alternative embodiment path with a virtual humanoid.  

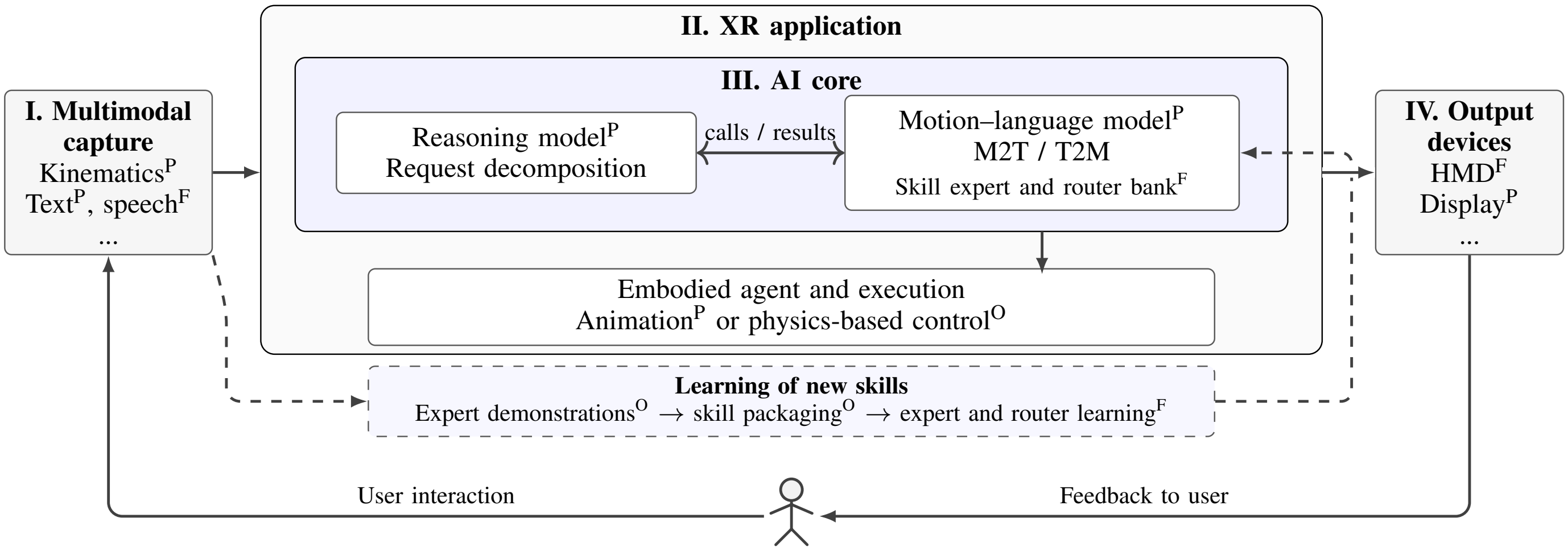
\begin{figure*}[t]
\centering
\resizebox{\textwidth}{!}{%
\begin{tikzpicture}[
  x=1cm,y=1cm,
  font=\footnotesize,
  box/.style={
    draw=black!65,
    rounded corners=2pt,
    align=center,
    inner sep=3pt
  },
  arr/.style={
    -{Latex[length=1.7mm]},
    thick,
    draw=black!75
  }]

\draw[rounded corners=4pt,fill=gray!4]
 (2.7,0) rectangle (13.5,3.55);
\node[font=\bfseries\footnotesize] at (8.1,3.32)
 {II. XR application};

\draw[rounded corners=3pt,fill=blue!5]
 (3.05,1.25) rectangle (13.15,3.02);
\node[font=\bfseries\footnotesize] at (8.1,2.79)
 {III. AI core};

\node[box,fill=white,text width=3.45cm,
      minimum height=.72cm]
 (reason) at (5.3,2.05)
{Reasoning model$^{\text{P}}$\\Request decomposition};
 
\node[box,fill=white,text width=3.8cm,
      minimum height=1.05cm]
 (motion) at (10.65,2.05)
{Motion--language model$^{\text{P}}$\\ M2T / T2M\\[1pt]
{\scriptsize Skill expert and router bank$^{\text{F}}$}};

\draw[arr,<->] (reason.east) --
 node[above,font=\scriptsize]{calls / results}
 (motion.west);

\node[box,fill=white,text width=8.4cm,
      minimum height=.58cm]
 (body) at (8.1,.48)
{Embodied agent and execution\\
Animation$^{\text{P}}$ or physics-based control$^{\text{O}}$};
 
\node[box,fill=gray!7,text width=1.9cm,
      minimum height=1.0cm]
 (input) at (1.15,1.85)
{\textbf{I. Multimodal capture}\\
Kinematics$^{\text{P}}$\\Text$^{\text{P}}$, speech$^{\text{F}}$\\...};

\node[box,fill=gray!7,text width=1.7cm,
      minimum height=.82cm]
 (out) at (15,1.85)
{\textbf{IV. Output devices}\\ HMD$^{\text{F}}$\\Display$^{\text{P}}$\\...};

\draw[arr] (10.65,1.25) -- (10.65,.81);

\node[box,dashed,fill=blue!3,
      text width=8.4cm,
      minimum height=.68cm,
      font=\scriptsize]
 (learning) at (8.1,-.48)
 {\textbf{Learning of new skills}\\
  Expert demonstrations$^{\text{O}}$ $\rightarrow$ skill packaging$^{\text{O}}$
  $\rightarrow$ expert and router learning$^{\text{F}}$};

\draw[arr,dashed,rounded corners=4pt]
 (input.south east)
 -- (2.35,.45)
 -- (2.35,-.48)
 -- (learning.west);

\draw[arr,dashed,rounded corners=3pt]
 (learning.east)
 -- (13.8,-.48)
 -- (13.8,2.05)
 -- (motion.east);

\draw[arr] (input.east) -- (2.7,1.85);
\draw[arr,preaction={draw=white,line width=3pt,-}]
 (13.5,1.85) -- (out.west);

\coordinate (userleft)  at (7.82,-1.65);
\coordinate (userright) at (8.38,-1.65);

\draw[thick,draw=black!75,fill=gray!10]
 (8.1,-1.38) circle (.11);

\draw[thick,draw=black!75,
      line cap=round,line join=round]
 (8.1,-1.49) -- (8.1,-1.78)
 (7.89,-1.62) -- (8.1,-1.53) -- (8.31,-1.62)
 (7.94,-1.94) -- (8.1,-1.78) -- (8.26,-1.94);


\draw[arr,rounded corners=4pt]
 (userleft)
 -- node[above,font=\scriptsize,align=center]
    {User interaction}
 (1.15,-1.65)
 -- (input.south);

\draw[arr,rounded corners=4pt]
 (out.south)
 -- (15,-1.65)
 -- node[above,font=\scriptsize,align=center]
    {Feedback to user}
 (userright);

\end{tikzpicture}}
\caption{Proposed architecture. Solid arrows show application-time data flow, including intended user interaction and feedback; dashed arrows show personalization from expert demonstrations. Virtual-character animation and physics-based humanoid execution are alternative embodiment paths within the XR application, distinct from output devices. Status: P\,=\,implemented in prototype (offline), O\,=\,tested offline, not integrated, F\,=\,planned (see Section~\ref{sec:results}).}
\label{fig:architecture}
\end{figure*}

\section{Architecture and Personalization Workflow}
\label{sec:architecture}
The proposed architecture links multimodal capture (I), an XR application (II) containing the AI core (III), and output devices (IV), as shown in Fig.~\ref{fig:architecture}. The dashed personalization workflow trains new experts and routers from demonstrations before deployment, separately from application-time inference.

\subsection{Multimodal Capture and Application Interfaces}
The capture interfaces are designed to support lightweight user interaction and detailed expert demonstrations, including full-body and hand kinematics and speech/text input. A shared kinematic representation, such as~\cite{pavlakos_expressive_2019}, connects capture, learning, and rendering through suitable feature converters. 
One instance of the XR application animates a virtual character. An alternative embodiment path drives a simulated humanoid via retargeting and policy execution (application-side physical grounding, also applicable to humanoid robots) as described in Section \ref{sec:physics}. 

\subsection{AI Core and Continual Learning}
\label{sec:workflow}
Following Motion-Agent~\cite{wu_motion-agent_2024}, the reasoning model interprets a request, decomposes it into subrequests, and invokes a motion-language model for M2T or T2M. For instance, a captured movement could be described, and then a variant could be demonstrated. 
For continual skill learning, we adopt the approach in~\cite{taetz_towards_2026}: a frozen backbone with separately trained LoRA adapters (experts). Per-expert autoencoders route inputs using reconstruction scores. This expert selection within a motion-language call is distinct from the reasoning model's selection and ordering of operations. Training and routing details are given in~\cite{taetz_towards_2026}. Based on this, the proposed personalization workflow comprises:
\begin{enumerate}
\item \textit{Baseline model:} Start from a compact SFM pretrained on general motion-language data.
\item \textit{Demonstration capture:} Record expert movements and descriptions with a task-appropriate capture configuration.
\item \textit{Skill packaging:} Convert demonstrations into aligned multimodal training tuples (e.g. motion-text examples) and verify preservation of relevant kinematics.
\item \textit{Parameter-efficient skill learning:} Train a new expert and router, evaluating the new skill and retention of earlier capabilities~\cite{taetz_towards_2026}.
\item \textit{Deployment and refinement:} Integrate the validated expert and router into the skill expert and router bank, execute its outputs through the application, and collect further demonstrations or corrections if needed.
\end{enumerate}

\section{Initial Implementation and Results}
\label{sec:results}
The status of each module is indicated in Figure~\ref{fig:architecture}. Continual-learning benchmark results on five HumanML3D tasks can be found in~\cite{taetz_towards_2026}.

\subsection{Multimodal Capture}
We tested three kinematic capture routes. Meta Quest 3, worn separately and assessed live via a custom Quest-to-SMPL-X conversion and visual inspection, provided useful head, hand, and finger tracking, while the built-in inference of leg movements from headset and controller input often differed from actual movement. Floor-based exercises such as Pilates could therefore not be captured with it. It remains the intended lightweight interface for user interaction and applications without detailed lower-body requirements. Research approaches such as~\cite{winkler_questsim_2022,lee_questenvsim_2023} may improve this, but were not evaluated here. 
Third-person monocular tracking~\cite{sun_monocular_2021} was fragile with partial visibility and non-frontal views. The IMU-based e-skin MEVA system~\cite{xenoma_eskin_meva} yielded more stable full-body capture and better preserved exercise-relevant kinematics in our qualitative observations. It also supplied foot-contact estimates~\cite{miezal_real-time_2017}. It was therefore used for capturing the Pilates demonstrations and may, depending on the application (e.g., rehabilitation), also be combined with an HMD for detailed live capture. 

\subsection{Motion-Agent and Minimal Unity Application}
The initial integration connects kinematic capture and text input to a Motion-Agent model pretrained on HumanML3D~\cite{guo_generating_2022}. SMPL-X~\cite{pavlakos_expressive_2019} interfaces convert captured kinematics into model-compatible features and decoded motion into an articulated body rendered in a minimal Unity application. Initial tests included motion description and text-conditioned motion generation/display for general movement classes represented in HumanML3D (such as walking). This integration connects motion-language inference to virtual embodiment, but does not yet demonstrate acquisition of a new exercise-specific skill through personalization. The prototype currently runs offline on recorded clips (HumanML3D, MEVA, Meta Quest 3) and typed text, and the Unity application visualizes the resulting movements as an animated  body on a desktop display. Integration into an interactive XR environment (live tracking, speech input, real-time inference, HMD output) and usability studies are planned. 

\subsection{Personalization Workflow and Pilates Reconstruction}
\begin{figure}
        \centering
        \includegraphics[width=0.9\linewidth]{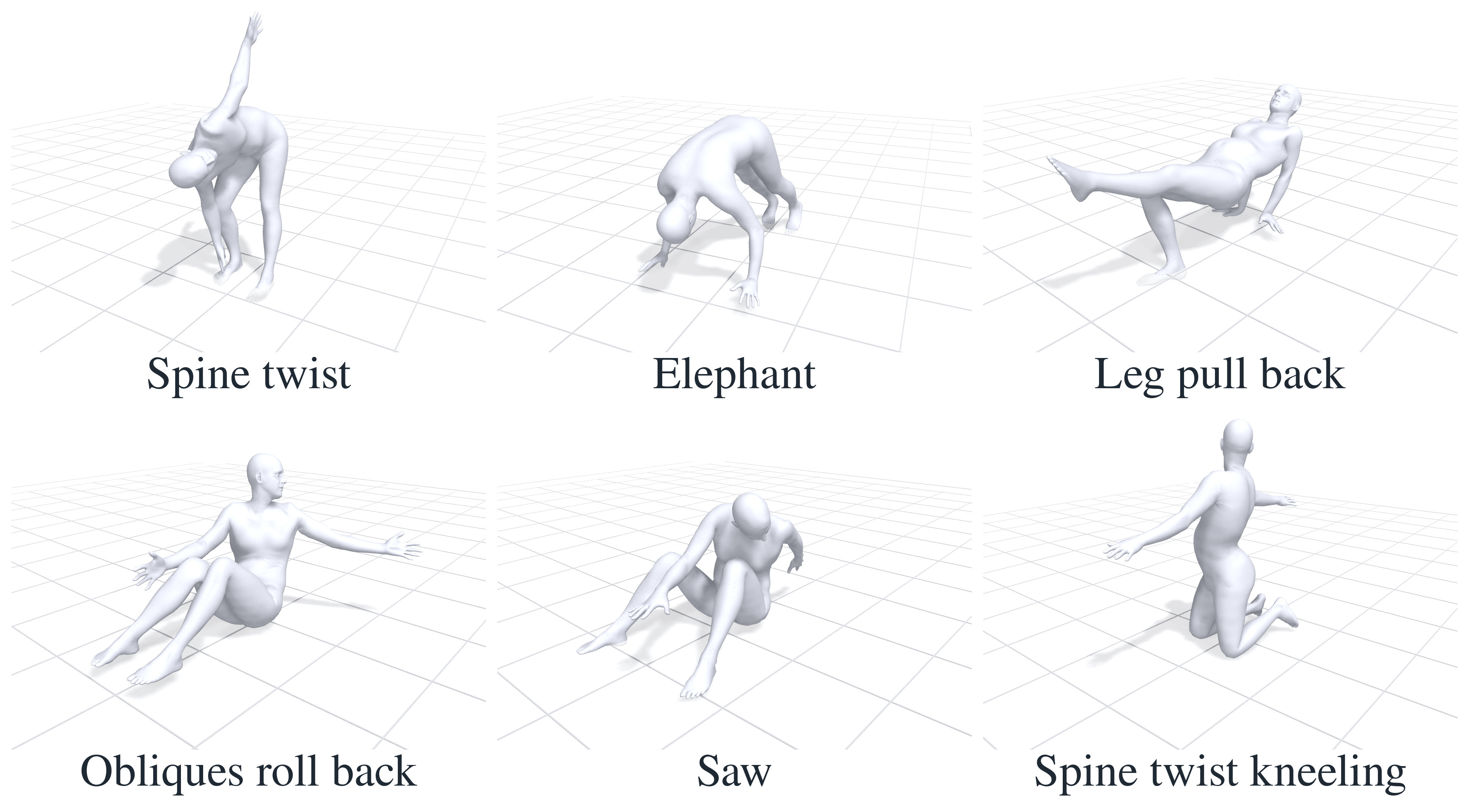}
        \caption{Illustration of the recorded Pilates exercises (performed by one author, with her consent). Note, every exercise starts and ends in a standing pose. Video and dataset: \cite{bleser_taetz_2026_25018700}}
        \label{fig:six_pilates_exercises}
\end{figure}

\begin{figure}[!t]
\centering
\includegraphics[width=0.9\linewidth]{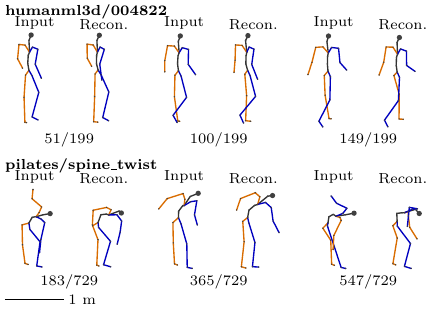}
\caption{Input vs. encoded/quantized/decoded kinematics at 25/50/75\% of each clip (horizontally aligned for display). Upper row: HumanML3D example, lower row: newly recorded Pilates exercise (spine twist).}
\label{fig:pilates-reference-compact}
\end{figure}

To extend the general-motion instance towards an exercise trainer, we began personalization according to the workflow described in Section~\ref{sec:workflow}, with six Pilates exercises demonstrated by one regular practitioner and captured using e-skin MEVA~\cite{xenoma_eskin_meva,bleser_taetz_2026_25018700}. Recordings were converted to SMPL-X~\cite{scitrack_meva_to_smplx} (see Fig. \ref{fig:six_pilates_exercises}) and paired with global and dense HumanML3D-style descriptions. During skill packaging (step 3, according to~\cite{taetz_towards_2026}), we discovered a reconstruction problem with the pre-trained motion encoder that led to a loss of exercise-relevant base pose and limb relationships (see Fig.~\ref{fig:pilates-reference-compact}, lower row) and prevented evaluation of the complete personalization workflow.
To further investigate this problem, we tested only the frozen motion tokenizer (VQ-VAE) from \cite{wu_motion-agent_2024}. 
We randomly selected five HumanML3D and five Pilates exercise clips and encoded, quantized and decoded each sequence. We then compared the original clips with the decoded ones. Qualitative results for selected examples are shown in Fig.~\ref{fig:pilates-reference-compact} and quantitative results are summarized in Table~\ref{tab:pilates-reference-compact}. In the table, global joint error averages Euclidean distances over $22$ joints and all frames in the selected sequences, after aligning the root poses in the initial frames. Global errors include root (including height) drift, which is not visible in Fig.~\ref{fig:pilates-reference-compact} (aligned for display). Root-relative error averages Euclidean distances over the remaining $21$ joints. Endpoint error is computed analogously over head, wrists, and ankles.
\begin{table}[!t]
\centering
\caption{Joint/endpoint error (cm): mean $\pm$ SD, five clips per domain.}
\label{tab:pilates-reference-compact}
\setlength{\tabcolsep}{3pt}
\begin{tabular}{@{}lrrrr@{}}
\toprule
Domain & Global & Root-rel. & Root-rel. endpoints \\
\midrule
HumanML3D & $37.91\pm54.77$ & $5.08\pm2.40$ & $7.74\pm3.16$ \\
Pilates & $77.17\pm51.32$ & $27.23\pm15.60$ & $38.98\pm16.63$ \\
\bottomrule
\end{tabular}
\end{table}
The results show that the global errors vary substantially in both domains, while the Pilates root-relative error over all joints is more than 5$\times$ higher compared to HumanML3D. The root-relative endpoint error shows a similar gap, confirming that endpoint relationships are lost.
Fig.~\ref{fig:pilates-reference-compact} shows this qualitatively for selected clips from both domains. While the HumanML3D input and reconstructed poses are similar, the Pilates decoded poses show clear differences with lost raised-arm configurations.
These results indicate that the pre-trained VQ-VAE shows global drift even on known movements (HumanML3D; also observed visually in reconstructed and generated motions) and does not preserve Pilates poses (root-relative errors).
%

\subsection{Alternative Embodiment and Physical Grounding}
\begin{figure}
        \centering
        \includegraphics[width=1\linewidth]{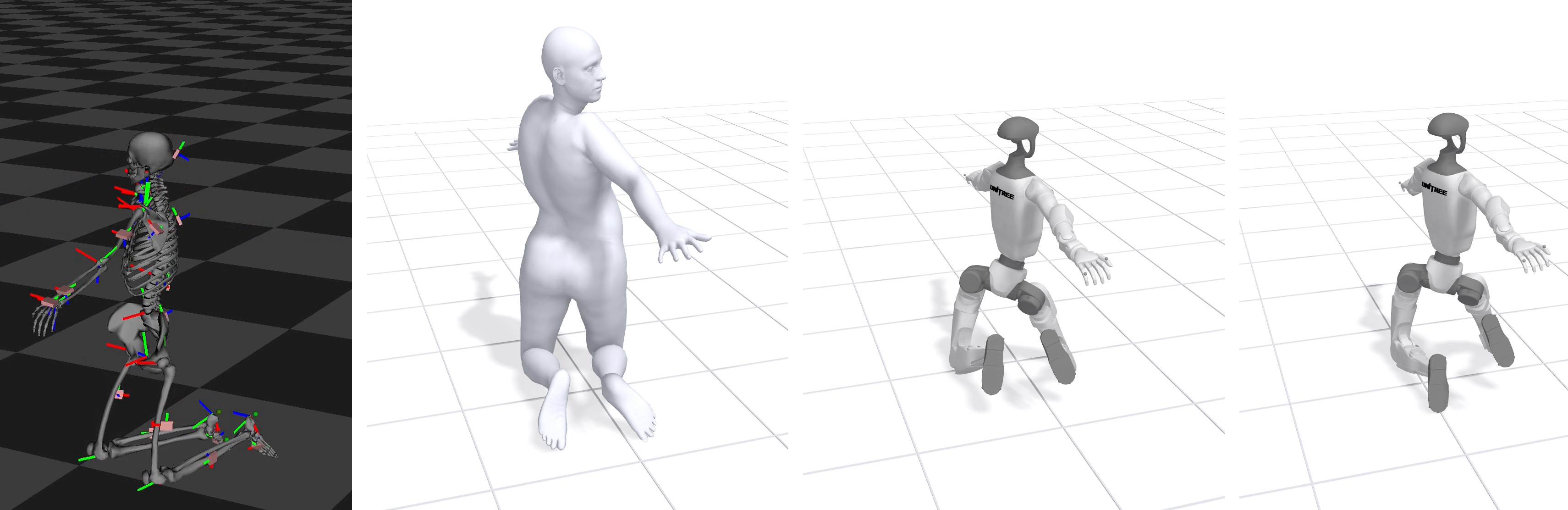}
        \caption{Pilates exercise "Spine twist kneeling" (from left to right): captured kinematics, SMPL-X body, retargeted to Unitree G1 (SOMA), BeyondMimic tracking policy simulated in Isaac Lab. Video: \cite{bleser_g1_video_2026}}
        \label{fig:motion_transfer_Unitree_G1}
\end{figure}

To investigate the feasibility of physics-based execution of the challenging (bent, floor-based, contact-rich) Pilates movements, we conducted experiments for a virtual Unitree G1, using the recorded demonstrations rather than generated motions, due to the reasons mentioned in the previous section.
We retargeted the six exercises (6.4\,min at 100\,Hz) with GMR~\cite{araujo_retargeting_2026}, OmniRetarget~\cite{yang_omniretarget_2025}, and SOMA Retargeter~\cite{saito_soma_2026,nvidia_somaretargeter_2026} on an i5-12600K CPU which took 3.5\,min with GMR, 28\,min with SOMA (5.4\,min on an RTX 5090 GPU), and 2.1\,h with OmniRetarget. In our visual assessment, SOMA Retargeter appeared most accurate. We then compared three tracking policies: one specialist trained per motion (BeyondMimic~\cite{liao_beyondmimic_2025}, about 4\,h per exercise in Isaac Lab~\cite{mittal_isaaclab_2025}) and two generalists pre-trained on large motion corpora and applied zero-shot (SONIC~\cite{luo_sonic_2025}, TWIST~\cite{ze_twist_2025}). Fig.~\ref{fig:motion_transfer_Unitree_G1} shows an example execution.
\noindent
All policies were executed in MuJoCo~\cite{todorov_mujoco_2012} on the same SOMA-retargeted references. Both generalists failed on the three seated exercises (criterion: torso height/tilt deviation from reference) when transitioning towards the floor. SONIC completed the remaining three (root-relative body position error 4.8--13.3\,cm) and performed worse with GMR-retargeted references, whereas TWIST failed on all six. The specialist completed four exercises (2.8--6.2\,cm) and failed only when standing up from the floor (elephant, leg pull back). 
Thus, floor-based whole-body movements with pose transitions remain challenging; SOMA Retargeter combined with SONIC (generalist) or a specialist was most promising in our preliminary experiments.

\section{Conclusion and Future Work}
This work-in-progress paper presented a proposed architecture and personalization workflow for continually adaptable and physically grounded motion agents in XR, an initial offline capture/text--Motion-Agent--Unity prototype, a Pilates dataset, and first reconstruction and physics-based execution studies. The reconstruction study revealed that the HumanML3D-pretrained quantized encoder fails to preserve exercise-relevant limb relationships and endpoints in Pilates exercises and exhibits global drift. Next, we will improve the motion encoding, e.g., via continuous latent representations as in MotionGPT3~\cite{zhu_motiongpt3_2025} or efficient online generation as in ARMFlow~\cite{geng_armflow_2025}, 
and complete and evaluate the personalization workflow on our Pilates dataset. Physics-based execution of generated motion from a newly learned skill, in simulation and on real humanoid robots, remains a further goal. Scene grounding, contact-aware generation, proactive clarification, and modular memory are longer-term directions.

\section*{Acknowledgment}
This work was partly funded by the IU International University of Applied Sciences via the Research Incubator IMA-XR.
\bibliographystyle{IEEEtran}
\bibliography{references_ieee_updated}
\end{document}